\RequirePackage[T1]{fontenc}
\documentclass[journal]{IEEEtran}
\usepackage[utf8]{inputenc}
\usepackage{amsmath,amssymb}
\usepackage{graphicx}
\usepackage{array,booktabs,tabularx}
\usepackage{cite}
\usepackage{xurl}
\usepackage{placeins}
\usepackage{float} % Keep experiment tables beside their discussion.
\usepackage[hidelinks]{hyperref}
\usepackage{algpseudocode}
\algrenewcommand\algorithmicrequire{\textbf{Input:}}
\algrenewcommand\algorithmicensure{\textbf{Output:}}
\algrenewcommand\algorithmicforall{\textbf{for each}}
\newcounter{algorithm}

\begin{document}
% Keep paragraph spacing regular on pages dominated by wide figures.
\raggedbottom
\title{Lambda Meta Genesis: A Self-Programming Agent Framework with Scoped Procedural Memory}
\newcommand{\LMGUniversity}{%
  College of Information Science\\
  and Technology\\
  Jinan University%
}
\newcommand{\LMGCompany}{%
  Meta Entropy Extreme Way\\
  Artificial Intelligence Technology\\
  (Guangzhou) Co., Ltd.%
}
% Keep the first line on a common baseline, regardless of the number of lines.
\newcommand{\LMGinfo}[1]{%
  {\small
    \parbox[t]{\linewidth}{%
      \vspace{0pt}\centering\strut#1\strut\par}\par}%
}
% Arguments: name, optional affiliation (use {} to omit), and email.
\newcommand{\LMGauthor}[3]{%
  \parbox[t]{0.31\textwidth}{%
    \centering
    #1\par
    \if\relax\detokenize{#2}\relax
      \LMGinfo{Guangzhou, China\\{\footnotesize\nolinkurl{#3}}}%
    \else
      \LMGinfo{\itshape #2}%
      {\small Guangzhou, China\par}%
      {\footnotesize\nolinkurl{#3}\par}%
    \fi
  }%
}

\author{%
\normalsize
\LMGauthor{Taiwu~Yao}{\LMGUniversity}{yaotaiwu@stu2026.jnu.edu.cn}\hspace{0.025\textwidth}%
\LMGauthor{Xinjie~Hou}{}{kj021320@126.com}\hspace{0.025\textwidth}%
\LMGauthor{Jingqing~Liang}{\LMGCompany}{upport@metenex.com}\par\vspace{0.8em}%
\LMGauthor{Haiyong~Guo}{\LMGUniversity}{312705ghy@stu2025.jnu.edu.cn}\hspace{0.025\textwidth}%
\LMGauthor{Yang~Liu}{\LMGUniversity}{liuy92292@gmail.com}\hspace{0.025\textwidth}%
\LMGauthor{Longxin~Lin\textsuperscript{*} and Lin~Cui\textsuperscript{*}}{\LMGUniversity}{{tlinlx,tcuillin}@jnu.edu.cn}%
% \LMGauthor{Lin~Cui\textsuperscript{*}}{\LMGUniversity}{tcuilin@jnu.edu.cn}\par\vspace{0.5em}%
\thanks{\protect\textsuperscript{*}Corresponding authors: Longxin Lin and Lin Cui.}%
}
\maketitle
\begin{abstract}
As large language model (LLM) agents increasingly undertake long-horizon tasks, their ability to accumulate and reuse executable experience across sessions becomes crucial for sustained task performance. Existing memory mechanisms often retain experience as textual records, leaving agents to reconstruct executable procedures for subsequent tasks. Although executable skill libraries enable direct reuse, previously acquired skills may depend on contextual information that is unavailable in new sessions. Moreover, successful execution in one context does not guarantee that a skill should be retained or shared across others. To address these challenges, we propose Lambda Meta Genesis (LMG), a self-programming agent framework that enables agents to accumulate and reuse executable skills and workflows across sessions without updating model parameters. LMG introduces Memory Continuation (MC), which organizes experience within hierarchical scopes and separates the assessment of immediate applicability from decisions about long-term retention and cross-session promotion. We evaluate the historical information retrieval and utilization capabilities of MC on two long-term memory benchmarks. With MC, the agent achieves 88.5\% accuracy on 757 questions from four LoCoMo conversations and 91.2\% on all 500 LongMemEval-S questions.
\end{abstract}

\section{Introduction}\label{introduction}

Large language model (LLM) agents can plan tasks, generate programs, and revise their actions in response to execution feedback~\cite{ref1,ref2,ref3}. Across sessions of a long-running project, an agent may need to apply the same rules to new inputs. Regenerating the program each time duplicates work and can introduce inconsistencies. Retaining the original program as a callable skill offers a way to preserve those rules. How can an agent accumulate and reuse executable skills and workflows without updating its model parameters?

Agent memory systems retrieve facts and past interactions to inform subsequent decisions~\cite{ref4,ref5,ref7,ref8}. Procedural memory encodes how to perform a task~\cite{ref6}. Textual reflections, extracted rules, and workflow descriptions guide action generation~\cite{ref23,ref24,ref10}, but the agent still has to translate that guidance into concrete actions. Voyager stores executable skills that the agent can retrieve and invoke directly~\cite{ref9}. Storing executable code still leaves open when a skill applies and which sessions should have access to it.

Consider a skill that validates a batch of records. Its description may match a new request even if the skill expects a different input schema or depends on a file available only in the original session. The rules may outlast the temporary files and intermediate results, yet apply only to one project. If all skills remain local, the agent may have to recreate them in every session. Sharing every successful skill risks carrying local assumptions into unrelated tasks. These trade-offs call for separate decisions about applicability, retention, and promotion to a broader scope.

We propose Lambda Meta Genesis (LMG), a self-programming agent framework with scoped procedural memory. LMG pairs a self-programming execution engine with the Memory Continuation (MC) service, which organizes facts, skills, and workflows within session, project, and root scopes. To assess applicability, the execution engine compares descriptions retrieved by MC with the current inputs and task constraints. It then fetches the executable definition of the selected skill or workflow on demand. LMG assesses newly generated programs and workflows for local retention after execution. A separate promotion decision determines whether a retained item becomes available to other sessions. Section~\ref{method} describes the framework.

Our contributions are threefold. First, we integrate skill and workflow reuse into task decomposition and execution, allowing agents to build on earlier programs while keeping model parameters fixed. Second, we introduce MC to manage the scope of reuse through separate decisions about applicability, retention, and promotion. Third, we evaluate how well an agent uses historical information retrieved by MC to answer questions about past dialogues. Accuracy reaches 88.5\% on 757 questions from four LoCoMo conversations~\cite{ref38} and 91.2\% on all 500 LongMemEval-S questions~\cite{ref39}. Within the LoCoMo sample, the agent answers single-hop and temporal questions more accurately than multi-hop questions.

\section{Related Work}\label{related-work}

\subsection{Program Generation and Task Execution}\label{program-generation-and-task-execution}

LLM agents can interact with external environments through tool calls or program generation. ReAct alternates reasoning and action and adjusts subsequent decisions using environmental feedback \cite{ref1}. ToolLLM builds a training and evaluation framework for tool use across a large API collection, while Toolformer uses self-supervised training to learn when to call tools, what arguments to pass, and how to use the results \cite{ref11,ref12}. PAL and Program of Thoughts represent model-generated solutions as programs and delegate computation to an external interpreter \cite{ref13,ref14}. CodeAct represents agent actions as executable code, allowing the model to combine tool calls with custom computations in a single action and adapt subsequent actions based on runtime feedback \cite{ref2}.

Program execution frameworks also address environment interaction, feedback-based revision, and multi-step scheduling. SWE-agent \cite{ref15} provides an interface between agents and development environments for software engineering, and OpenHands \cite{ref3} offers a platform for developing and running software agents. TaskWeaver converts user requests to executable code and exposes plugins as callable functions for data analysis \cite{ref16}. MOSS combines code generation with runtime context management, carrying Python context across turns while isolating local variables \cite{ref17}. Self-Debugging revises programs using code explanations and available execution feedback, while Self-Refine improves outputs iteratively using model-generated feedback \cite{ref18,ref19}. LLMCompiler uses dependencies among function calls to schedule calls that can run in parallel. AutoGen and MetaGPT coordinate tasks through multi-agent conversations and structured collaboration workflows, respectively \cite{ref20,ref21,ref22}.

This work focuses on the connection between program execution and cross-session reuse. For tasks that require execution, LMG uses current inputs and available memory at decomposition time to invoke existing skills, generate new programs, or organize multi-step workflows. Combinators specify control relationships, and explicit ports carry data between steps. The execution engine checks workflow structure and port references. Based on errors or result validation feedback, it revises eligible steps within a retry limit. Programs and workflows produced during execution can enter memory after checks and assessment, making them available for retrieval and invocation in later tasks.

\subsection{Agent Memory and Experience Reuse}\label{agent-memory-and-experience-reuse}

Research on agent memory investigates how agents recover relevant information from earlier interactions and reuse existing methods. MemGPT moves information across storage tiers to expand the information available within a limited context window \cite{ref4}. Generative Agents record experiences, form reflections, and retrieve relevant memories for behavioral planning \cite{ref5}. A-Mem dynamically links memory items and updates their representations, while Mem0 extracts, consolidates, and retrieves important information from ongoing interactions \cite{ref7,ref8}. CoALA distinguishes semantic, episodic, and procedural memory from a cognitive architecture perspective, providing a framework for describing the roles of facts, experiences, and callable procedures in agents \cite{ref6}.

Existing methods store and reuse experience in several forms. Reflexion saves textual reflections to guide later attempts. ExpeL extracts rules from task experiences and recalls those rules and related experiences in subsequent tasks \cite{ref23,ref24}. Agent Workflow Memory (AWM) induces reusable workflows from task trajectories and provides the model with step descriptions and action examples to guide future action generation \cite{ref10}. Voyager uses feedback to improve programs in Minecraft and stores executable skill code in a library for subsequent retrieval and invocation \cite{ref9}. The storage form determines how experience can be reused. Textual reflections and rules inform decisions, workflow examples guide action generation, and executable skills can be invoked directly.

% Queue the wide architecture figure on page 2 so it appears at the top of page 3.
\begin{figure*}[!t]
\centering
\includegraphics[width=\textwidth,height=0.88\textheight,keepaspectratio]{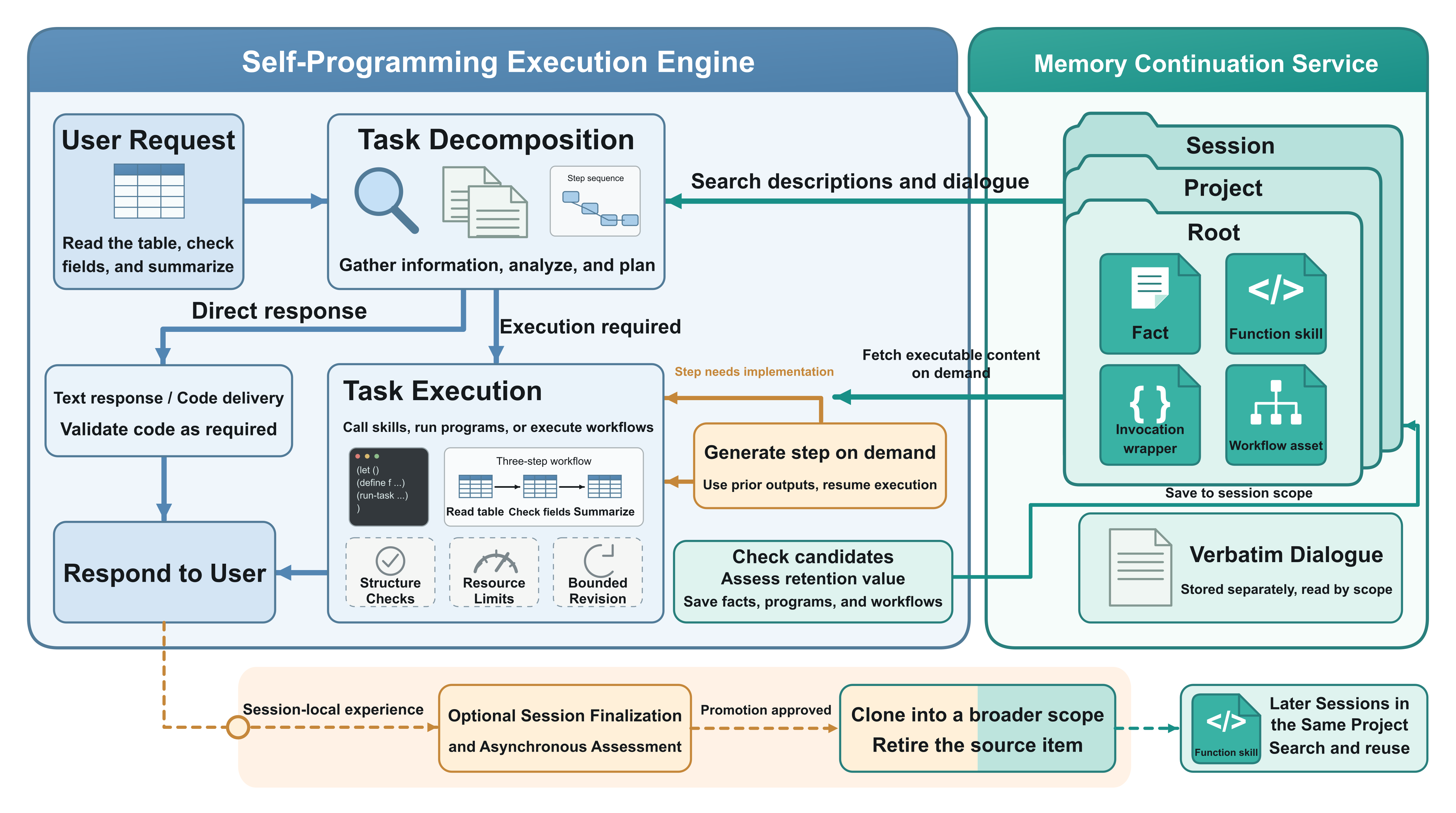}
\caption{Coordination between execution and memory in LMG.}
\label{fig:1}
\end{figure*}

LMG's Memory Continuation service manages both task-derived facts and executable experience. Executable items include function skills, invocation wrappers, and parameterizable workflows. The system first searches item descriptions in the current session and its ancestor scopes. The execution engine then checks applicability against task inputs and constraints. After selection, the system fetches executable content on demand so that the engine can invoke a function skill or run a workflow. Newly acquired executable experience may be saved in the current session after checks and an assessment of retention value. Items suitable for cross-session reuse can be promoted to a broader scope following an independent assessment. The service maintains items using usage signals and decay rules. Section \ref{method} details retrieval, execution, retention, and promotion.

\section{LMG Design}\label{method}

\subsection{Framework Overview}\label{framework-overview}

As shown in Fig.~\ref{fig:1}, LMG consists of a self-programming execution engine and the Memory Continuation service. The engine comprises a task decomposition component, which determines processing steps using the user goal, current inputs, and available experience, and a task execution component, which runs selected skills, newly generated programs, or multi-step workflows. Memory Continuation stores facts, procedural experience, and verbatim dialogue and manages retention and reuse scope. The two components connect through experience retrieval, program fetching, and candidate retention.

Task processing begins by identifying the current session and its project. The decomposition component gathers information from the request and accessible memories and produces a direct answer, a program, or a multi-step workflow as needed. For workflows it specifies control relationships and data dependencies among steps. When execution is needed, the execution component fetches relevant skills or workflows, evaluates programs, advances the steps, and returns the result. Structural checks, resource limits, and bounded feedback-based revisions constrain execution, as detailed in Sections~\ref{task-decomposition-and-composition} and~\ref{execution-validation-and-resource-control}.

New facts, programs, and workflows produced during a task may be written to the current session's memory after checks and a retention-value assessment. For reuse in later sessions in the same project, the execution side separately assesses cross-session value, and the memory service saves approved items to a broader scope and retires the original items under the promotion rules. The system provides item descriptions and relevant dialogue as needed and fetches executable content once a procedural item has been selected. The engine decides how to apply experience to a task, and the memory service handles storage, retrieval, and ongoing maintenance. Section \ref{memory-retrieval-and-lifecycle-management} describes retrieval and lifecycle management.

\subsection{Task Decomposition and Composition}\label{task-decomposition-and-composition}

\subsubsection{Task and Program Representation}\label{task-and-program-representation}

A task comprises a goal, current inputs, memory context, and completion requirements. In a multi-step task, nested combinators organize execution relationships, and ports connect step inputs and outputs. Steps may declare outputs, downstream steps obtain data by referencing upstream results, and the workflow can accept inputs supplied at task start. Port values are held in runtime state for data transfer during execution and do not automatically become persistent memories.

Persistent memory contains four item types: facts (is), function skills (defn), invocation wrappers (funcall), and workflow assets (flow). Each item records its environment, name, natural-language description, version, and associated metadata. Facts record textual content, and the other types also store a program definition, an invocation form, or a workflow structure. Natural-language descriptions state purpose, inputs, outputs, and applicability conditions for retrieval and selection. After an executable item is selected, its executable content is fetched on demand. Dialogue is stored separately for lookup and verification in later tasks.

The engine represents programs in Racket using S-expressions \cite{ref25}. A workflow step can describe a task as a natural-language intent, invoke a stored function skill, evaluate a deterministic expression, or nest another workflow. At runtime, an intent step prompts the model to generate an implementation using upstream results and available memory. Deterministic expressions perform local computations directly. The memory service handles storage and retrieval, and the execution engine parses and runs programs.

\subsubsection{Task Composition Based on Interfaces and Port Dependencies}\label{task-composition-based-on-interfaces-and-port-dependencies}

\begin{figure*}[!t]
\centering
\includegraphics[width=\textwidth,height=0.88\textheight,keepaspectratio]{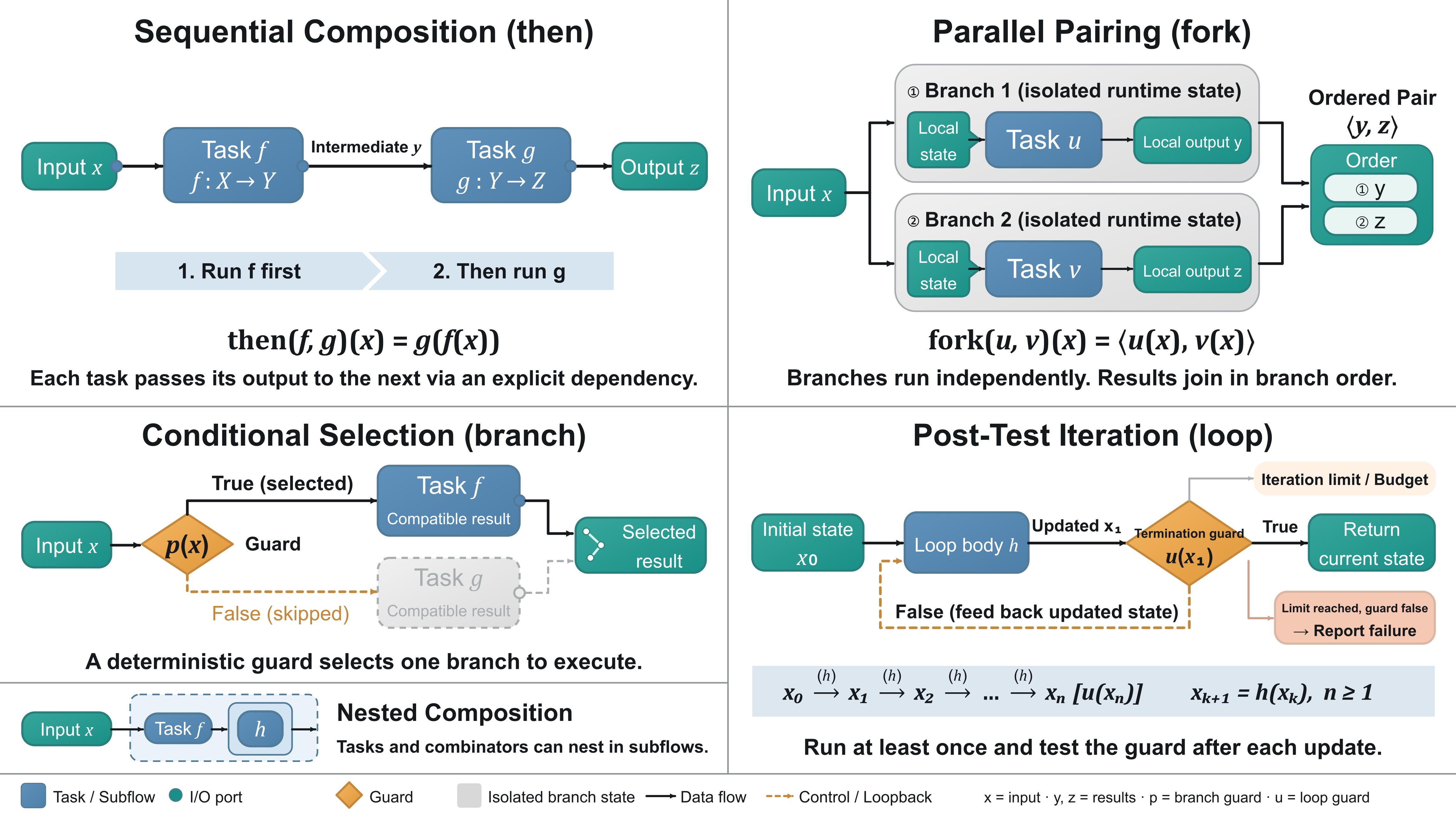}
\caption{Dependencies and control relationships for the four combinators.}
\label{fig:2}
\end{figure*}

Fig.~\ref{fig:2} illustrates the four composition patterns in terms of abstract inputs, computations, and results. To explain their algebraic interpretation, we use a simplified pure-function model in which task state spaces are objects and skill computations with explicit inputs and outputs are maps. Two computations with compatible interfaces can be written as follows:

\begin{equation}
f:X\to Y,\qquad g:Y\to Z.
\label{eq:1}
\end{equation}
Sequential composition (then). In the pure-function model, then passes the output of the first computation to the second:

\begin{equation}
\begin{gathered}
\operatorname{then}(f,g)=g\circ f\colon X\to Z,\\
\operatorname{then}(f,g)(x)=g(f(x)).
\end{gathered}
\label{eq:2}
\end{equation}
In sequential composition, the output of the first computation becomes the input to the second. In actual workflows, skill invocations and deterministic expressions obtain upstream data through explicit ports. Consecutive intent steps may also use the preceding step's completion value as generation context. These dataflow requirements do not constitute a general static type proof. In the pure-function model, function composition satisfies associativity and the identity laws:

\begin{equation}
\begin{gathered}
h\circ(g\circ f)=(h\circ g)\circ f,\\
\operatorname{id}_{Y}\circ f
=f=f\circ\operatorname{id}_{X}.
\end{gathered}
\label{eq:3}
\end{equation}
Equations \eqref{eq:1}--\eqref{eq:3} give an abstract account of computations with compatible interfaces. The interpreter follows the workflow structure and checks port declarations, references, and available skill signatures. The execution path handles exceptions and runtime limits separately.

Parallel pairing (fork). For two computations with a shared input and no ordering dependency, fork pairs their results:

\begin{equation}
\begin{gathered}
\operatorname{fork}(u,v)
=\langle u,v\rangle\colon X\to Y\times Z,\\
\operatorname{fork}(u,v)(x)=(u(x),v(x)).
\end{gathered}
\label{eq:4}
\end{equation}
The projections that extract the two components of the pair satisfy:

\begin{equation}
\pi_Y\circ\langle u,v\rangle=u,\qquad\pi_Z\circ\langle u,v\rangle=v.
\label{eq:5}
\end{equation}
Multiple branches compute independently from the same input and join their results on completion. Binary pairing generalizes to a list of completion values for multiple branches. In the implementation, fork creates a separate Place for each branch, prevents branches from referencing one another's ports before the join, and joins results in declaration order. This isolates runtime state. Conflicts over a shared external resource are outside the scope of this mechanism.

Conditional selection (branch). The branch combinator selects a path using a deterministic guard. In the pure-function model, the two paths must return values in compatible result spaces:

\begin{equation}
\operatorname{branch}(p,a,e)(x)=\begin{cases}
a(x),&p(x)=1,\\
e(x),&p(x)=0.
\end{cases}
\label{eq:6}
\end{equation}
In Fig.~\ref{fig:2}, the computation follows f if p(x) is true and g otherwise. The implementation uses Racket truth semantics, under which only \#f is false, and executes only the selected branch. Guard structure, references, and permitted vocabulary are checked at load time. Steps that produce values referenced by guards must declare structural predicate checks. A guard evaluation exception is treated as false. Load-time checks provide no guarantee of full semantic correctness.

Post-test iteration (loop). The loop combinator executes the body before evaluating a termination guard. Let h denote the state update and u the termination predicate. For a loop that completes within a finite number of iterations, the abstract semantics are:

\begin{equation}
\begin{gathered}
x_{k+1}=h(x_k),\\
n=\min\{k\geq 1:u(x_k)=1\},\\
\operatorname{loop}(h,u)(x_0)=x_n.
\end{gathered}
\label{eq:7}
\end{equation}
In Equation \eqref{eq:7}, n is at least 1 because the body executes before the guard is evaluated. A cross-iteration reference that reads a prior iteration's port before the current iteration produces a value requires an initial value for the first iteration. Nested combinators and explicit ports express control and data dependencies. Loops are bounded by an iteration limit and configurable time and call budgets. If the guard remains false until a limit is reached, execution reports failure. The equation itself provides no termination proof.

The four combinators express sequencing, parallel branches, conditional selection, and post-test iteration. A workflow can establish its structure in advance and generate concrete implementations when intent steps run, allowing task decomposition to incorporate information obtained at runtime.

\subsection{Execution Validation and Resource Control}\label{execution-validation-and-resource-control}

Before execution, the interpreter validates the format of each step, checks that step identifiers are unique, and verifies that data reads refer to declared outputs. For steps that depend on earlier results, it checks that the execution order makes those results available and prevents parallel branches from reading each other's outputs before the join. For existing skills, it checks availability and validates argument names against the definition. Any loop that reads the previous iteration's result requires an initial value for its first iteration. Deterministic expressions and guards are checked for disallowed operations and state modifications. If validation fails, the interpreter reports the specific issue to the model for revision within a fixed limit. When that limit is exceeded, it applies the configured fallback rules.

After a step produces a result, the executor checks its data form against the rules configured for that step. If the result fails validation, eligible steps can regenerate their implementation using the feedback. If a check itself cannot execute, the executor follows the failure rules so that errors in checks are handled independently of errors in generated programs. Requirements stated in natural language do not automatically become executable checks. These checks are related to runtime checking in program contract research \cite{ref26,ref27}. They cover the configured conditions and establish no guarantee that the program completed the user task correctly.

The workflow advances according to the composition patterns defined in Section \ref{task-decomposition-and-composition}. Sequential steps run in order, conditional branches execute only the selected path, and parallel branches run in separate Racket Places \cite{ref28,ref29}. Each branch receives the existing inputs and memory information it is allowed to read, stores intermediate results in its own runtime environment, and returns results to the parent workflow on completion. When a step fails, the configured policy can report an error, skip the step, or stop execution early. Later steps that require the output of a skipped step are also skipped.

Program execution is subject to time and memory limits, which can be configured through Racket's sandbox evaluation interface \cite{ref30}. Workflows can also set budgets for model generations and execution time, and cap loop iterations. Execution errors and certain result validation failures can be fed back to the model for a bounded number of revisions. When a failure involves an identified operation such as a file modification, the affected path stops automatic retries to avoid repeated execution after the environment has changed. Current controls primarily govern computational resources and internal branch state. Coverage of file and network access remains incomplete, and conflicts over external resources shared by parallel branches are not detected automatically. Execution records are initially held in runtime state and logs. Only items selected after a retention-value assessment are written to memory.

\begin{figure*}[!t]
\centering
\includegraphics[width=\textwidth,height=0.88\textheight,keepaspectratio]{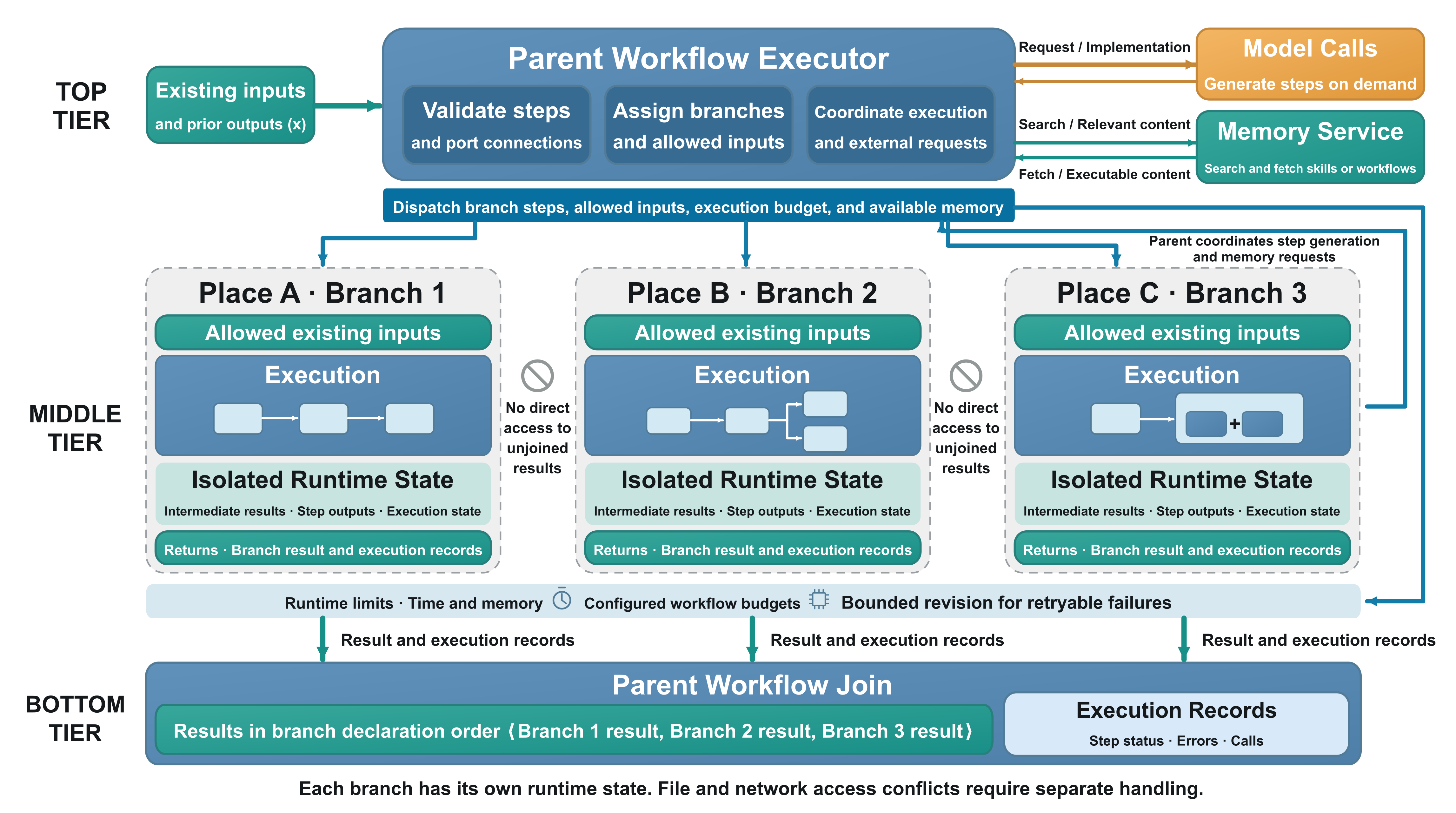}
\caption{Place-based isolation and result joining for fork branches.}
\label{fig:3}
\end{figure*}

Fig.~\ref{fig:3} shows how the parent workflow passes each Place its steps, existing inputs, execution budget, and available memory information. Each Place independently maintains its computation state and step results. The parent workflow coordinates step-level requests for program generation, skill fetching, and memory retrieval. Nested skill calls within a program can still fetch the required content directly through the service interface. Model calls use a common interface. After the branches finish, the parent aggregates their results and execution records in declaration order. Separate runtime environments are created for parallel branches. Ordinary steps execute without creating individual autonomous agents.

\subsection{Memory Retrieval and Lifecycle Management}\label{memory-retrieval-and-lifecycle-management}

The memory service supplies the execution engine with relevant facts and skills and maintains records saved during tasks. It uses scoped retrieval, filtering, and ranking to select items, and reinforcement, decay, promotion, and cleanup to maintain their availability and reuse scope. The service is built with Spring Boot and stores memory records in PostgreSQL \cite{ref31,ref32}. Following the transactional outbox pattern \cite{ref33}, it writes memory records and pending index update events in the same transaction. A background process then uses those events to update the vector index.

\subsubsection{Scope Visibility and Memory Retrieval}\label{scope-visibility-and-memory-retrieval}

Environment frames form a tree linked by parent pointers. The current session environment (session) typically belongs to a project environment (project), which in turn connects to the root environment (root). A child environment can follow the parent pointers to access memory in its ancestors without copying all items locally. Let \(c\) be the current environment, \(\mathcal{M}\) the set of all memory items, \(C(m)\) the environment of item \(m\), and \(Anc(c)\) the set of ancestors of the current environment. The memory visible in the current environment and its ancestors is:

\begin{equation}
\mathcal{M}_{\mathrm{chain}}(c)=\{m\in\mathcal{M}:C(m)\in\{c\}\cup\operatorname{Anc}(c)\}.
\label{eq:8}
\end{equation}
To distinguish scope-based visibility from additional sharing, we can express the visible set as the union of the ancestor-chain set and an explicitly shared set:

\begin{equation}
\mathcal{M}_{\mathrm{vis}}(c)=\mathcal{M}_{\mathrm{chain}}(c)\cup\mathcal{M}_{\mathrm{share}}(c).
\label{eq:9}
\end{equation}
The current standalone implementation uses the ancestor chain to determine candidate recall scope, so the shared set in Equation \eqref{eq:9} is empty. Cross-user sharing authorization is outside the current implementation. Items are further filtered by type, active status, and asset rules. Scheduled tasks and legacy scope lists are excluded from automatic recall, and delisted workflows are excluded from retrieval. The AccessPolicy interface provides an extension point for replacing the access decision, with an allow-by-default policy in standalone operation. Dialogue access scope is determined separately from the ancestor-chain rules for memory items.

Let \(q\) denote the query and \(m\) a visible memory item. Work on hybrid retrieval describes the complementarity of semantic and lexical matching and approaches to score fusion \cite{ref34,ref35}. Our method combines semantic similarity and a text matching score into the relevance evidence score \(E(q,m)V(q,m)T(q,m)\), with weights \(w_{v}\) and \(w_{t}\), respectively:

\begin{equation}
\begin{gathered}
E(q,m)=w_v V(q,m)+w_t T(q,m),\\
V(q,m)=\frac{v_q^{\mathsf T}v_m}
{\lVert v_q\rVert_2\lVert v_m\rVert_2}.
\end{gathered}
\label{eq:10}
\end{equation}
Here, \(v_{q}\) and \(v_{m}\) denote the vectors for the query and the memory description, respectively, and superscript \(\mathsf{T}\) denotes the transpose. Let \(n_{q}\) be the total number of query terms and \(H(q,m)\) the number of matching terms. For queries containing terms, the basic text matching score is the proportion of query terms matched:

\begin{equation}
\begin{gathered}
T(q,m)=\frac{H(q,m)}{n_q},\\
0\leq H(q,m)\leq n_q,\qquad n_q>0.
\end{gathered}
\label{eq:11}
\end{equation}
Queries and memory descriptions use the same tokenization rules. Contiguous Chinese text is expanded into character bigrams. The lexical channel takes the greater of term coverage and any applicable approximate matching signal. Vector retrieval uses pgvector \cite{ref36}, and approximate text matching uses pg\_trgm \cite{ref37} where applicable. Semantic retrieval requires a configured text embedding model. When vectors are unavailable, the system can still retrieve items by text and name matching. E contains only query-related evidence. Activation and recency serve as ranking priors and cannot by themselves admit irrelevant items.

The service restricts recall in each channel by type and active status within the current environment and its ancestor chain. The vector and lexical channels each retrieve a bounded set of candidates, which are merged with exact name matches into \(U(q,c)\). Consequently, vector scores need not be computed for every visible record. Let \(\chi\) denote the type and status requirements and \(P\) denote an exact name match. Ordinary candidates must meet either the evidence-score threshold or the term-hit threshold. The single-query admission rule and admitted candidate set are:

\begin{equation}
\medmuskip=2mu
\thickmuskip=3mu
\begin{gathered}
G(q,m)=P(q,m)\vee[E(q,m)\geq\theta_E]
\vee[H(q,m)\geq\theta_H],\\
C(q,c)=\{m\in U(q,c):
\chi(q,m)\land G(q,m)\}.
\end{gathered}
\label{eq:12}
\end{equation}
In Equation \eqref{eq:12}, \(\theta_{E}\) and \(\theta_{H}\) are the evidence-score and term-hit thresholds, respectively. Exact name matches can bypass these thresholds. The base ranking score for admitted candidates combines relevance, activation, and recency:

\begin{equation}
\begin{aligned}
F_t(m)&=\exp\!\left(-\frac{\max\{0,t-t_u(m)\}}{\tau_F(\ell(m))}\right),\\
S_t(q,m)&=E(q,m)+w_a A(m)+w_f F_t(m).
\end{aligned}
\label{eq:13}
\end{equation}
Here, \(t\) is the current time, \(A(m)\) is the activation read at query time, and \(t_{u}(m)\) is the time of the most recent write or qualifying use, recorded as the item's last update time. The quantities \(\ell(m)\) and \(\tau_{F}\) denote the environment level and the recency time constant, respectively, using consistent time units. Let \(d(m)\) be a status-based downweighting factor, set to 1 for ordinary records and configured to downweight invalid or superseded records. The method returns the top \(K\) items in descending lexicographic order of the exact-name indicator and adjusted score:

\begin{equation}
\begin{gathered}
S_t^*(q,m)=d(m)S_t(q,m),\\
\mathcal{R}_K(q,c)=
\operatorname{TopK}_{m\in C(q,c)}
\big(P(q,m),S_t^*(q,m)\big).
\end{gathered}
\label{eq:14}
\end{equation}
In Equation \eqref{eq:14}, the primary sort key is P, which prioritizes exact name matches. The second key is the adjusted aggregate score. Ties are resolved by stable rules based on review status, trust, time, and identifier. If fewer than K candidates are available, all are returned. If none are available, the result is empty. For multi-query expansion, each memory is scored separately against each query. The original query keeps its weight, variant aggregate scores are rescaled, and the maximum is used. Admission uses the maximum evidence score and maximum term-hit count across queries without applying the variant score rescaling.

Before a retrieved skill can be selected, the system must determine whether the program is suitable for the current task. Let \(\mathcal{M}_{p}\) be the memory set of reusable skills and \(x\) the current task inputs. The set of applicable skills \(\mathcal{K}(q,c,x)\) is:

\begingroup
\small
\begin{equation}
\medmuskip=1.5mu
\thickmuskip=2mu
\thinmuskip=1.5mu
\mathcal{K}(q,c,x)=\{m\in\mathcal{R}_K(q,c):
m\in\mathcal{M}_p\land\operatorname{Applicable}(m,q,x)\}.
\label{eq:15}
\end{equation}
\endgroup
The model assesses applicability against the skill description, current inputs, and task constraints. The executor supplements this assessment with mechanical checks of available signatures, references, and structural conditions. Applicable in Equation \eqref{eq:15} expresses a selection criterion. A complete semantic decision procedure is outside the scope of the design. Retrieval returns descriptions, and the selected skill's definition is fetched later through the fetching interface for execution.

Algorithm~\ref{alg:1} presents a simplified single-query procedure for relevance-based admission and ranking; $N_H$ denotes the term-hit threshold $\theta_H$ used above. The rules above extend it to multiple queries, and program bodies are fetched in a subsequent read. Separating candidate generation, admission, and final presentation lets activation and recency adjust rank while preserving the role of relevance evidence in admission.

\begin{figure}[!t]
\begin{minipage}{\columnwidth}
\refstepcounter{algorithm}\label{alg:1}
\small\raggedright
\hrule\vspace{3pt}
\textbf{Algorithm 1. Memory Retrieval}\par
\vspace{3pt}\hrule\vspace{3pt}
\begin{algorithmic}[1]
\Require Query $q$; weights $w_v,w_t,w_a,w_f$; relevance threshold $\theta_E$; term-hit threshold $N_H$.
\Ensure Ordered memory list $R$ (possibly empty).
\State Initialize the candidate list $L$
\State Construct the visible memory set $M$ for $q$
\ForAll{$m\in M$}
    \State Compute $V(q,m)$, $T(q,m)$, and $H(q,m)$
    \State $F(m)\gets\exp\!\left(-\frac{\max\{0,t-t_u(m)\}}{\tau_F(\ell)}\right)$
    \State $E(q,m)\gets w_vV(q,m)+w_tT(q,m)$
    \If{$E(q,m)\geq\theta_E$ \textbf{or} $H(q,m)\geq N_H$}
        \State $S(q,m)\gets E(q,m)+w_aA(m)+w_fF(m)$
        \State Append $(m,S(q,m))$ to $L$
    \EndIf
\EndFor
\State Sort $L$ by $S(q,m)$ in descending order; take the top $K$ memories to form $R$
\State \Return $R$
\end{algorithmic}
\vspace{3pt}\hrule
\end{minipage}
\end{figure}

Fact lookup and skill search share this retrieval process. Additional same-domain content is joined at read time by matching domain tags and does not affect admission or reinforcement. Session loading is queryless and selects recent resources (results) and stable background (ambient) by activation multiplied by recency. The two sections have separate budgets, and invalid or superseded stable facts are excluded from ambient. The host then assembles preloaded items, query matches, collected material, and relevant session evidence in separate context sections. The server's top-K results, the content actually injected, and executable-body fetching are distinct stages.

\subsubsection{Skill Retention and the Memory Lifecycle}\label{skill-retention-and-the-memory-lifecycle}

\begin{figure*}[!t]
\centering
\includegraphics[width=\textwidth,height=0.88\textheight,keepaspectratio]{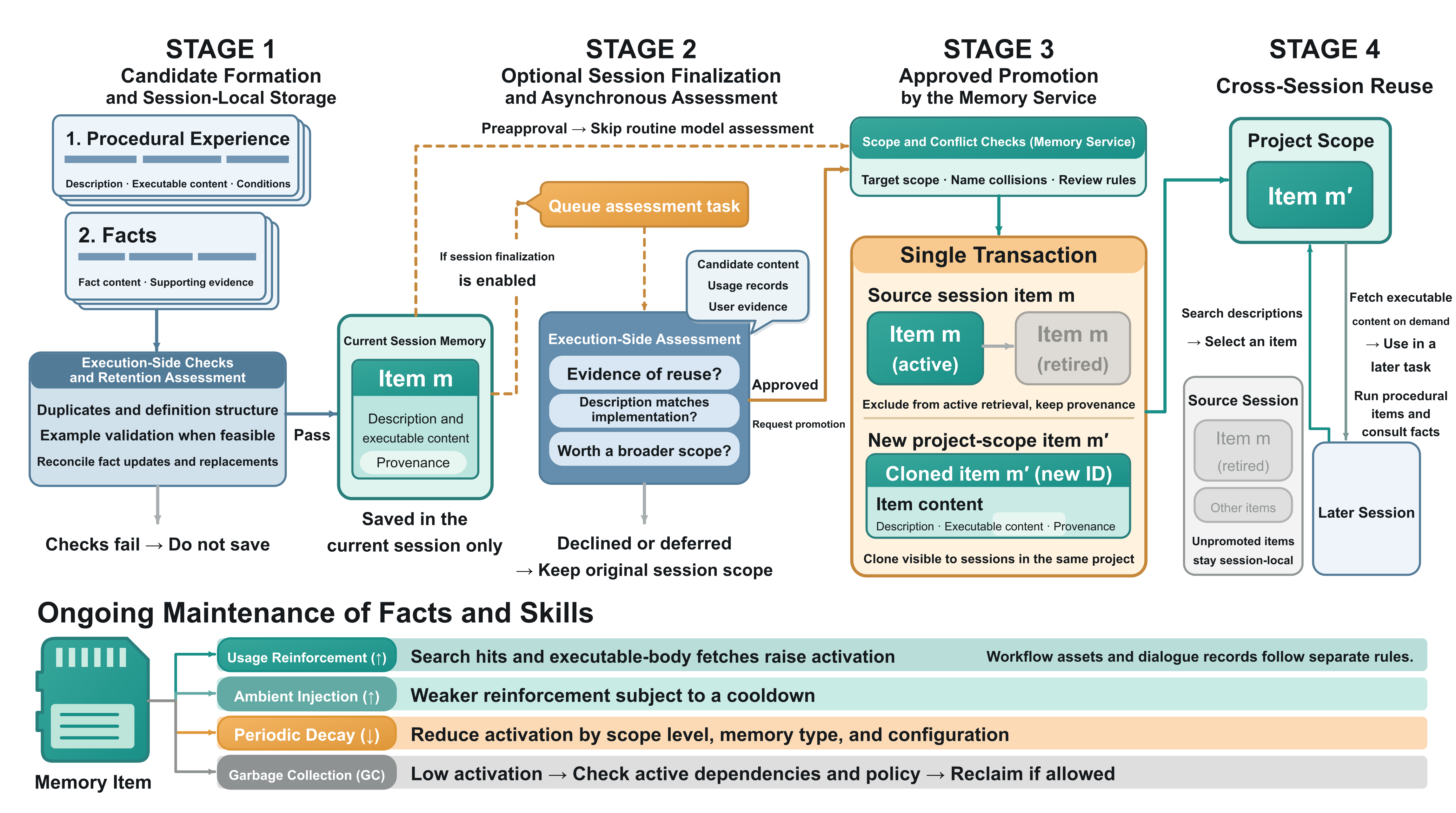}
\caption{Local consolidation, asynchronous promotion, and cross-session reuse.}
\label{fig:4}
\end{figure*}

Fig.~\ref{fig:4} distinguishes local consolidation from scope expansion. A new program produced after successful execution or validation is first assessed for consolidation. The decision to retain it depends on duplicate detection, definition structure, and, when conditions permit, execution tests with examples and the corresponding initialization conditions. The stored content preferentially uses the exact definition that was executed, avoiding implicit dependencies on residual session bindings or temporary workflow ports. Automatically consolidated items are first written to the session scope. An explicit user request for persistent retention can carry preapproval, while duplicate, structural, and validation checks still apply. Fact reconciliation handles restatements, updates, and supersession.

Tiered reinforcement. Let \(A(m)\) and \(A^{+}(m)\) denote activation before and after an update, let \(e\) denote a signal event, and let \(\delta(e)\) be its reinforcement increment. Search hits and executable-body fetches provide active-use signals. Stable background injection provides a weaker signal. For active items that pass event eligibility and cooldown checks, the update is:

\begin{equation}
A^+(m)=\min\{1,A(m)+\delta(e)\}.
\label{eq:16}
\end{equation}
The default increments for search hits and executable-body fetches are 0.05 and 0.10, respectively, with \(t_{u}(m) \leftarrow t\). The default increment for ambient injection is 0.002, with at most one reinforcement per item every 24 hours by default and no update to \(t_{u}\). Preloading into results, description-only reads, and promotion scans do not reinforce items. Creation and content updates also refresh \(t_{u}\). The tiers reflect how an item was read. They provide no guarantee that the model used it correctly or that the skill ran successfully.

For an ordinary item subject to decay, let \(t_{d}(m)\) denote the last maintenance time, \(t_{b}(m)\) the beginning of the current decay interval, \(\kappa(m)\) the memory type, and \(\tau_{A}(\ell(m),\kappa(m)) > 0\) the effective time constant determined by scope level and type. The interval starts at the later of the last touch and the last maintenance time:

\begin{equation}
\begin{gathered}
t_b(m)=\max\{t_d(m),t_u(m)\},\\
A^+(m)=A(m)\exp\!\left(
-\frac{\max\{0,t-t_b(m)\}}
{\tau_A(\ell(m),\kappa(m))}
\right),\\
t_d(m)\leftarrow t.
\end{gathered}
\label{eq:17}
\end{equation}
Maintenance updates only \(t_{d}\) and preserves \(t_{u}\), so periodic decay is not counted as use. The exempt policy bypasses decay and threshold-based garbage collection (GC). Workflows (flow), dialogue records, and special tasks follow their own rules. Retrieval recency is a ranking signal, while activation decay is a maintenance operation. Their default time constants are coordinated. Root-scope items are exempt from maintenance and can still lose recency in ranking.

Independent assessment and promotion. The server scans active records at the session level. Let \(\theta_{p}(Session)\) denote the candidate threshold and \(P_{a}(m)\) denote preapproval. The scan condition is:

\begin{equation}
\resizebox{0.89\columnwidth}{!}{%
$\displaystyle
\operatorname{Eligible}(m)=[\ell(m)=\mathrm{Session}]
\land[A(m)>\theta_p(\mathrm{Session})\vee P_a(m)].$%
}
\label{eq:18}
\end{equation}
Eligible determines only which items the server identifies as scan candidates. When session finalization is enabled, the framework merges newly captured facts and assesses candidates asynchronously. When the session write manifest and use counts are available, newly created, non-preapproved candidates other than is must have at least two direct or nested invocations in total to enter the assessment queue. Facts are exempt from this threshold, though facts with citations require verification against user evidence. Preapproval bypasses routine model assessment. Ordinary candidates are assessed for retention value within budget. The use threshold alone does not establish cross-session generalization.

In the target environment \(c'\), promotion creates a new item \(m'\). Let \(B(m)\) represent content such as the description and executable body. The relationship between the original and the copy, and the copy's initial activation, are:

\begin{equation}
\begin{gathered}
m'\neq m,\qquad C(m')=c',\\
B(m')=B(m),\qquad A(m')=A_{\mathrm{init}}.
\end{gathered}
\label{eq:19}
\end{equation}
The target is usually the project to which the source session belongs. An explicitly specified alternative target still requires policy and access approval. The content relation in Equation \eqref{eq:19} describes the cloning operation only. In the same transaction, the service writes the copy, records its promotion provenance, logically retires the source item, and removes the source from the vector index. The source row remains as a tombstone for traceability. It is excluded from active-item reads. Other sessions in the same project access the promoted copy under Equation \eqref{eq:8}. A name collision rolls back the entire operation. Promotion establishes no guarantee of cross-task generalization and does not automatically rewrite dependencies.

Decay and garbage collection for ordinary items depend on scope level and type. By default, the entire root scope is exempt, while ordinary facts and skills in session and project scopes undergo maintenance. Project-scoped skills are no longer retained indefinitely by design. Low-activation items are collected only if they have no active dependencies and governance permits removal. Workflows use a separate candidate time to live (TTL) and runtime state, and armed tasks and other special items have additional exceptions. Skill failure counters and explicit invalidation operations reside at the service layer. Feedback from execution errors does not by itself constitute automatic failure reporting.

Algorithm~\ref{alg:2} presents the simplified reinforcement, decay, promotion, and destruction rules. Tiered signals, scope exemptions, and asynchronous assessment are specified separately in the surrounding text. In remote service mode, finalization first persists the event. A background worker then claims a lease, verifies reuse evidence, assesses candidates in batches, and finally commits promotions and records the outcome. Preapproval bypasses routine model assessment and remains subject to service governance. Retirement of the source and cloning into the target are atomic. Dialogue retention and workflow runtime state are maintained separately from ordinary-item reinforcement and promotion.

\begin{figure}[!t]
\begin{minipage}{\columnwidth}
\refstepcounter{algorithm}\label{alg:2}
\small\raggedright
\hrule\vspace{3pt}
\textbf{Algorithm 2. Memory Lifecycle: Reinforcement, Decay, Promotion, and Destruction}\par
\vspace{3pt}\hrule\vspace{3pt}
\begin{algorithmic}[1]
\Require Event $e$; related memory $m$; related memory set $M$; current time $t$.
\Ensure Updated memory state.
\If{$e$ is a reinforcement event}
    \ForAll{valid memory $m\in M$}
        \State $A(m)\gets\min\{1,A(m)+\Delta\}$; $t_u(m)\gets t$
        \If{$A(m)>\theta_p(\ell)$ \textbf{or} $P_a(m)$}
            \State Create a copy $m'$ in the target environment
            \State $A(m')\gets 0.6$
            \State Record the provenance of $m'$
            \State Mark the source memory $m$ as superseded
        \EndIf
    \EndFor
\ElsIf{$e$ is a decay event}
    \ForAll{valid memory $m\in M$}
        \State $t_b(m)\gets\max\{t_d(m),t_u(m)\}$
        \State $A(m)\gets A(m)\exp\!\left(-\frac{t-t_b(m)}{\tau_A(\ell)}\right)$
        \State $t_d(m)\gets t$
        \If{$A(m)<\theta_{\mathrm{gc}}(\ell)$}
            \State Destroy $m$
        \EndIf
    \EndFor
\EndIf
\State \Return updated memory state
\end{algorithmic}
\vspace{3pt}\hrule
\end{minipage}
\end{figure}

Algorithm~\ref{alg:1} identifies relevant candidates, and Algorithm~\ref{alg:2} maintains item state and reuse scope. Search hits and executable-body fetches can refresh the last-touch time. Periodic decay is excluded from usage accounting, and background injection uses a weaker signal with a cooldown. Promotion follows an independent assessment. After a successful commit, the source item is removed from active reads. Automated cleanup is subject to dependency and governance checks. Together, these mechanisms connect capability use in the current task with retrieval and reuse in later tasks.

\subsubsection{Dialogue Retention and Workflow Reuse}\label{dialogue-retention-and-workflow-reuse}

When dialogue retention is enabled, the system stores verbatim user messages and assistant responses with their timestamps, speaker roles, and sessions. Later tasks can search by relevance and read the associated context, or browse dialogue chronologically. By default, a read initiated in one session can cover other sessions in the same project without changing the storage scope of facts or skills. Dialogue records have a retention period measured from creation and are removed on expiry. They follow a separate lifecycle from item reinforcement, decay, and promotion.

Reusable workflows are stored as flow items with a domain-specific language (DSL) representation, a purpose, and applicability conditions. Retrieval first provides the workflow description. After selection, the system fetches the workflow and checks supplied input names against its declarations. New task inputs can then be used with the saved step structure. A newly saved workflow has candidate status. When the execution side reports success or fallback, the service updates the counts of consecutive successes and fallbacks and changes the status to stable once the rules are met. These states reflect observed runtime feedback and provide no guarantee of correctness on other tasks. Candidate workflows follow a separate retention period and are maintained independently of activation decay for ordinary skills.

\FloatBarrier

\section{Experiments and Analysis}\label{experiments-and-analysis}

\subsection{Experimental Design}\label{experimental-design}

We examine LMG's use of historical information in two parts.

First, we compare two ways of supplying information: Memory Continuation (MC) and direct input of the full dialogue history. MC retrieves historical information pertinent to each question on demand. The full-history approach supplies the model with all dialogue associated with the question. We compare MC question-answering accuracy with an existing full-history input baseline to examine performance under the two information conditions.

Second, we report aggregate MC results on four LoCoMo conversation groups and on LongMemEval-S, and analyze results by group and question type. We distinguish tasks such as single-hop and multi-hop retrieval, temporal reasoning, knowledge updates, and cross-session aggregation to examine how different information requirements affect performance and identify the main barriers to complete answers.

The historical-dialogue question-answering experiments primarily examine memory retrieval and information use. Question-answering accuracy does not isolate the effects of program execution or memory maintenance.

\subsection{Datasets and Evaluation Metric}\label{datasets-and-evaluation-metric}

We use two historical-dialogue question-answering benchmarks, LoCoMo \cite{ref38} and LongMemEval-S \cite{ref39}.

For LoCoMo, we select four conversation groups: conv-26, conv-30, conv-41, and conv-42. They contain 199, 105, 193, and 260 questions, respectively, for a total of 757. The questions cover five task types: multi-hop, temporal, open-domain knowledge, single-hop, and adversarial. Single-hop questions generally require locating an explicit fact, whereas multi-hop questions require integrating information from different locations. Temporal questions involve identifying dates and temporal relationships. Open-domain knowledge questions require combining dialogue content with external common knowledge. Adversarial questions test whether the system recognizes when the dialogue history provides no basis for an answer.

LongMemEval-S contains 500 questions. We report results for seven categories: single-session assistant information, single-session user information, temporal reasoning, knowledge updates, cross-session aggregation, abstention, and preference-based recommendations. These categories cover information extraction from different sources, temporal relations, distinguishing old and new facts, integrating information across sessions, and responding when evidence is insufficient.

We use accuracy as the evaluation metric:

\[\mathrm{Accuracy}=\frac{N_{\mathrm{correct}}}{N}\times100\%.\]

Here, Ncorrect is the number of answers rated fully correct, and N is the total number of questions in the evaluation set. An answer is fully correct if it meets the reference answer's requirements for meaning and coverage of essential information. An answer that contains correct information but omits essential points is rated partially correct. Only fully correct answers count toward the accuracy numerator. Percentages are reported to one decimal place.

The aggregate evaluation uses 757 LoCoMo questions and 500 LongMemEval-S questions. The existing LoCoMo full-history baseline covers only conv-26, so the comparison uses the 199 questions covered by both conditions in that group. The other three LoCoMo groups contribute to the aggregate and question-type analyses. The LongMemEval-S comparison uses all 500 questions.

\subsection{Comparison of MC and Full-History Input}\label{comparison-of-mc-and-full-history-input}

We compare two ways of supplying dialogue history. MC retrieves relevant historical information through the memory service and provides it to the model, which uses it with the current question to generate an answer. Full-history input places all dialogue associated with the question directly in the model's context, leaving the model to locate the evidence.

\begin{table}[H]
\centering
\caption{Accuracy with MC and full-history input}
\label{tab:1}
\small
\setlength{\tabcolsep}{4pt}
\renewcommand{\arraystretch}{1.18}
\begin{tabularx}{\columnwidth}{@{}>{\raggedright\arraybackslash}p{0.23\columnwidth}*{2}{>{\centering\arraybackslash}X}@{}}
\toprule
 & \textbf{LoCoMo conv-26 (199 questions)} & \textbf{LongMemEval-S (500 questions)} \\
\midrule
Full-history input & 73.4\% & 89.4\% \\
MC & 89.4\% & 91.2\% \\
\bottomrule
\end{tabularx}
\end{table}

As shown in Table~\ref{tab:1}, MC has higher reported accuracy than the full-history input baseline on both evaluation sets. On the 199 LoCoMo conv-26 questions, MC answers 178 correctly and full-history input answers 146 correctly, a difference of 32 questions, or 16.1 percentage points based on the counts. On LongMemEval-S, MC answers 456 correctly and full-history input answers 447 correctly, a difference of 9 questions, or 1.8 percentage points.

The approaches differ in how historical information enters the model's context. Full-history input preserves all historical content and relies primarily on the answering model to locate and filter relevant information. MC supplies task-relevant memories before the model answers, allowing it to organize its answer around the retrieved information. In the reported results, on-demand access through MC is associated with higher question-answering accuracy, with a larger numerical difference on LoCoMo.

\subsection{Analysis by Question Type}\label{analysis-by-question-type}

We report aggregate and question-type results for MC across four LoCoMo conversation groups and LongMemEval-S.

\begin{table}[H]
\centering
\caption{Aggregate MC results on the two evaluation sets}
\label{tab:2}
\footnotesize
\setlength{\tabcolsep}{1.5pt}
\renewcommand{\arraystretch}{1.18}
\begin{tabularx}{\columnwidth}{@{}>{\raggedright\arraybackslash}p{0.29\columnwidth}*{5}{>{\centering\arraybackslash}X}@{}}
\toprule
\textbf{Dataset} & \textbf{Questions} & \shortstack{\textbf{Fully}\\\textbf{correct}} & \shortstack{\textbf{Partially}\\\textbf{correct}} & \textbf{Incorrect} & \textbf{Acc.} \\
\midrule
LoCoMo & 757 & 670 & 37 & 50 & 88.5\% \\
LongMemEval-S & 500 & 456 & 12 & 32 & 91.2\% \\
\bottomrule
\end{tabularx}
\end{table}

MC answers 670 of 757 LoCoMo questions correctly, for an accuracy of 88.5\%, and 456 of 500 LongMemEval-S questions correctly, for an accuracy of 91.2\%. The partially correct counts describe the composition of answers that are less than fully correct. Only fully correct answers count toward accuracy.

Table~\ref{tab:3} presents results for the four LoCoMo conversation groups.

\begin{table}[H]
\centering
\caption{LoCoMo accuracy by conversation group}
\label{tab:3}
\small
\setlength{\tabcolsep}{4pt}
\renewcommand{\arraystretch}{1.18}
\begin{tabularx}{\columnwidth}{@{}Xccc@{}}
\toprule
\textbf{Conversation group} & \textbf{Questions} & \textbf{Correct} & \textbf{Accuracy} \\
\midrule
conv-26 & 199 & 178 & 89.4\% \\
conv-30 & 105 & 93 & 88.6\% \\
conv-41 & 193 & 177 & 91.7\% \\
conv-42 & 260 & 222 & 85.4\% \\
\midrule
\textbf{Total} & \textbf{757} & \textbf{670} & \textbf{88.5\%} \\
\bottomrule
\end{tabularx}
\end{table}

Accuracy ranges from 85.4\% to 91.7\% across the four conversation groups. The highest accuracy is for conv-41, and the lowest is for conv-42. Aggregate accuracy is the proportion of correct answers across all questions.

\begin{table}[H]
\centering
\caption{LoCoMo results by question type}
\label{tab:4}
\footnotesize
\setlength{\tabcolsep}{1.5pt}
\renewcommand{\arraystretch}{1.18}
\begin{tabularx}{\columnwidth}{@{}>{\raggedright\arraybackslash}p{0.29\columnwidth}*{5}{>{\centering\arraybackslash}X}@{}}
\toprule
\textbf{Question type} & \textbf{Questions} & \shortstack{\textbf{Fully}\\\textbf{correct}} & \shortstack{\textbf{Partially}\\\textbf{correct}} & \textbf{Incorrect} & \textbf{Acc.} \\
\midrule
Multi-hop & 111 & 80 & 24 & 7 & 72.1\% \\
Temporal & 130 & 118 & 5 & 7 & 90.8\% \\
Open-domain knowledge & 32 & 19 & 4 & 9 & 59.4\% \\
Single-hop & 311 & 296 & 4 & 11 & 95.2\% \\
Adversarial & 173 & 157 & 0 & 16 & 90.8\% \\
\midrule
\textbf{Total} & \textbf{757} & \textbf{670} & \textbf{37} & \textbf{50} & \textbf{88.5\%} \\
\bottomrule
\end{tabularx}
\end{table}

Single-hop questions have the highest accuracy of the five types, at 95.2\%, indicating strong performance in locating explicit facts in dialogue. Temporal and adversarial questions both reach 90.8\%, suggesting that the system can handle time-related information and identify questions unsupported by the dialogue history in most cases.

Multi-hop accuracy is 72.1\%, with 24 answers rated partially correct. These questions require connecting evidence from several locations, so retrieving only locally relevant information may leave answers incomplete. The number of partially correct answers points to multi-evidence integration and coverage of essential answer points as areas for further investigation.

Open-domain knowledge questions have the lowest accuracy, at 59.4\%. They require common knowledge or inference in addition to recalling information from the dialogue. Correct retrieval of dialogue content alone is insufficient to ensure a correct answer. This category contains 32 questions, so the result describes performance on this sample.

Table~\ref{tab:5} presents results by question type on LongMemEval-S.

\begin{table}[H]
\centering
\caption{LongMemEval-S results by question type}
\label{tab:5}
\footnotesize
\setlength{\tabcolsep}{1.5pt}
\renewcommand{\arraystretch}{1.18}
\begin{tabularx}{\columnwidth}{@{}>{\raggedright\arraybackslash}p{0.29\columnwidth}*{5}{>{\centering\arraybackslash}X}@{}}
\toprule
\textbf{Question type} & \textbf{Questions} & \shortstack{\textbf{Fully}\\\textbf{correct}} & \shortstack{\textbf{Partially}\\\textbf{correct}} & \textbf{Incorrect} & \textbf{Acc.} \\
\midrule
Single-session assistant information & 56 & 55 & 0 & 1 & 98.2\% \\
Single-session user information & 64 & 62 & 1 & 1 & 96.9\% \\
Temporal reasoning & 127 & 120 & 1 & 6 & 94.5\% \\
Knowledge updates & 72 & 68 & 1 & 3 & 94.4\% \\
Cross-session aggregation & 121 & 108 & 3 & 10 & 89.3\% \\
Abstention & 30 & 26 & 0 & 4 & 86.7\% \\
Preference-based recommendations & 30 & 17 & 6 & 7 & 56.7\% \\
\midrule
\textbf{Total} & \textbf{500} & \textbf{456} & \textbf{12} & \textbf{32} & \textbf{91.2\%} \\
\bottomrule
\end{tabularx}
\end{table}

Accuracy on single-session assistant and user information is 98.2\% and 96.9\%, respectively, indicating that the system reliably locates explicit content in these sessions. Accuracy on temporal reasoning and knowledge updates is 94.5\% and 94.4\%, respectively, reflecting the system's ability to handle temporal constraints and distinguish old from new facts in these samples.

Cross-session aggregation accuracy is 89.3\%, below both single-session information extraction categories. Cross-session tasks require retrieving several relevant passages and counting, combining, or exhaustively listing information. This places greater demands on evidence coverage than locating a single fact. Abstention accuracy is 86.7\%, with some answers still mishandling missing information.

Preference-based recommendations have the lowest accuracy on this evaluation set, at 56.7\%, with another 6 answers rated partially correct. These questions require recovering historical user information and turning it into recommendations that meet multiple requirements. The gap relative to single-session fact extraction illustrates that retrieving historical information and producing a complete answer consistent with user preferences are distinct tasks.

Results across both datasets show higher accuracy on explicit fact extraction and time-related tasks. Tasks requiring evidence from multiple locations, external knowledge, or open-ended recommendations leave more room for improvement.

\section{Conclusion}\label{conclusion}

We present Lambda Meta Genesis (LMG), a self-programming agent framework that connects structured artifact generation and the execution of programs and combinator-based workflows with scoped experience reuse. Memory Continuation stores four types of memory items and separate dialogue records. It supports reuse by retrieving descriptions and fetching executable content on demand. At session load, it supplies recent resources and stable background separately. Memory maintenance combines reinforcement for different read behaviors with decay configured by scope level and item type. The framework performs consolidation checks, fact reconciliation, and promotion assessment. The service broadens visibility for approved items by cloning them into the target environment and retiring their source records.

Our historical-dialogue question-answering experiments examine how memory use varies by information supply and question type. MC reports accuracies of 89.4\% on the 199 LoCoMo questions covered by both conditions and 91.2\% on the 500 LongMemEval-S questions, compared with 73.4\% and 89.4\% for full-history input. The results from different evaluation stages support a descriptive comparison and do not isolate the contribution of any individual mechanism. Aggregate accuracy across all 757 LoCoMo questions is 88.5\%. Results by question type show stronger performance on explicit fact extraction and time-related tasks, with room for improvement in multi-hop integration, open-domain knowledge, and preference-based recommendations.

Future work will hold the execution framework, memory service, and feature settings fixed when evaluating cross-session skill and workflow reuse success rates, model call costs, memory retention quality, and the effects of ablating individual maintenance mechanisms. We will also extend general-purpose contracts, semantic validation, and permission isolation for file and network access. The effects of reading related dialogue and including associated memories on multi-evidence question answering also need separate measurement to distinguish retrieval coverage, evidence organization, and final answer quality.

\FloatBarrier
% Balance the final reference page; adjust this number after substantial edits.


\begin{thebibliography}{39}
\bibitem{ref1} Shunyu Yao, Jeffrey Zhao, Dian Yu, et al. ReAct: Synergizing Reasoning and Acting in Language Models. In ICLR, 2023. \url{https://openreview.net/forum?id=WE_vluYUL-X}

\bibitem{ref2} Xingyao Wang, Yangyi Chen, Lifan Yuan, et al. Executable Code Actions Elicit Better LLM Agents. In ICML, PMLR 235, pp. 50208--50232, 2024. \url{https://proceedings.mlr.press/v235/wang24h.html}

\bibitem{ref3} Xingyao Wang, Boxuan Li, Yufan Song, et al. OpenHands: An Open Platform for AI Software Developers as Generalist Agents. In ICLR, 2025. \url{https://arxiv.org/abs/2407.16741}

\bibitem{ref4} Charles Packer, Sarah Wooders, Kevin Lin, et al. MemGPT: Towards LLMs as Operating Systems. arXiv preprint arXiv:2310.08560, 2023. \url{https://arxiv.org/abs/2310.08560}

\bibitem{ref5} Joon Sung Park, Joseph C. O'Brien, Carrie J. Cai, Meredith Ringel Morris, Percy Liang, and Michael S. Bernstein. Generative Agents: Interactive Simulacra of Human Behavior. In UIST, Article 2, pp. 1--22, 2023. \url{https://doi.org/10.1145/3586183.3606763}

\bibitem{ref6} Theodore R. Sumers, Shunyu Yao, Karthik Narasimhan, and Thomas L. Griffiths. Cognitive Architectures for Language Agents. Transactions on Machine Learning Research, 2024. \url{https://arxiv.org/abs/2309.02427}

\bibitem{ref7} Wujiang Xu, Zujie Liang, Kai Mei, Hang Gao, Juntao Tan, and Yongfeng Zhang. A-Mem: Agentic Memory for LLM Agents. In NeurIPS, vol. 38, 2025. \url{https://proceedings.neurips.cc/paper_files/paper/2025/hash/19909c36f51abc4856b4560aff3d36d6-Abstract-Conference.html}

\bibitem{ref8} Prateek Chhikara, Dev Khant, Saket Aryan, Taranjeet Singh, and Deshraj Yadav. Mem0: Building Production-Ready AI Agents with Scalable Long-Term Memory. arXiv preprint arXiv:2504.19413, 2025. \url{https://arxiv.org/abs/2504.19413}

\bibitem{ref9} Guanzhi Wang, Yuqi Xie, Yunfan Jiang, et al. Voyager: An Open-Ended Embodied Agent with Large Language Models. Transactions on Machine Learning Research, 2024. \url{https://arxiv.org/abs/2305.16291}

\bibitem{ref10} Zora Zhiruo Wang, Jiayuan Mao, Daniel Fried, and Graham Neubig. Agent Workflow Memory. In ICML, PMLR 267, pp. 63897--63911, 2025. \url{https://proceedings.mlr.press/v267/wang25bx.html}

\bibitem{ref11} Yujia Qin, Shihao Liang, Yining Ye, et al. ToolLLM: Facilitating Large Language Models to Master 16000+ Real-world APIs. In ICLR, 2024. \url{https://arxiv.org/abs/2307.16789}

\bibitem{ref12} Timo Schick, Jane Dwivedi-Yu, Roberto Dessì, et al. Toolformer: Language Models Can Teach Themselves to Use Tools. In NeurIPS, vol. 36, 2023. \url{https://proceedings.neurips.cc/paper_files/paper/2023/hash/d842425e4bf79ba039352da0f658a906-Abstract-Conference.html}

\bibitem{ref13} Luyu Gao, Aman Madaan, Shuyan Zhou, et al. PAL: Program-aided Language Models. In ICML, PMLR 202, pp. 10764--10799, 2023. \url{https://proceedings.mlr.press/v202/gao23f.html}

\bibitem{ref14} Wenhu Chen, Xueguang Ma, Xinyi Wang, and William W. Cohen. Program of Thoughts Prompting: Disentangling Computation from Reasoning for Numerical Reasoning Tasks. Transactions on Machine Learning Research, 2023. \url{https://arxiv.org/abs/2211.12588}

\bibitem{ref15} John Yang, Carlos E. Jimenez, Alexander Wettig, et al. SWE-agent: Agent-Computer Interfaces Enable Automated Software Engineering. In NeurIPS, vol. 37, 2024. \url{https://proceedings.neurips.cc/paper_files/paper/2024/hash/5a7c947568c1b1328ccc5230172e1e7c-Abstract-Conference.html}

\bibitem{ref16} Bo Qiao, Liqun Li, Xu Zhang, et al. TaskWeaver: A Code-First Agent Framework. arXiv preprint arXiv:2311.17541v3, 2024. \url{https://arxiv.org/abs/2311.17541v3}

\bibitem{ref17} Ming Zhu and Yi Zhou. MOSS: Enabling Code-Driven Evolution and Context Management for AI Agents. arXiv preprint arXiv:2409.16120, 2024. \url{https://arxiv.org/abs/2409.16120}

\bibitem{ref18} Xinyun Chen, Maxwell Lin, Nathanael Schärli, and Denny Zhou. Teaching Large Language Models to Self-Debug. In ICLR, 2024. \url{https://arxiv.org/abs/2304.05128}

\bibitem{ref19} Aman Madaan, Niket Tandon, Prakhar Gupta, et al. Self-Refine: Iterative Refinement with Self-Feedback. In NeurIPS, vol. 36, 2023. \url{https://proceedings.neurips.cc/paper_files/paper/2023/hash/91edff07232fb1b55a505a9e9f6c0ff3-Abstract-Conference.html}

\bibitem{ref20} Sehoon Kim, Suhong Moon, Ryan Tabrizi, et al. An LLM Compiler for Parallel Function Calling. In ICML, PMLR 235, pp. 24370--24391, 2024. \url{https://proceedings.mlr.press/v235/kim24y.html}

\bibitem{ref21} Qingyun Wu, Gagan Bansal, Jieyu Zhang, et al. AutoGen: Enabling Next-Gen LLM Applications via Multi-Agent Conversation. In COLM, 2024. \url{https://openreview.net/attachment?id=BAakY1hNKS&name=pdf}

\bibitem{ref22} Sirui Hong, Mingchen Zhuge, Jiaqi Chen, et al. MetaGPT: Meta Programming for A Multi-Agent Collaborative Framework. In ICLR, 2024. \url{https://arxiv.org/abs/2308.00352}

\bibitem{ref23} Noah Shinn, Federico Cassano, Ashwin Gopinath, Karthik Narasimhan, and Shunyu Yao. Reflexion: Language Agents with Verbal Reinforcement Learning. In NeurIPS, vol. 36, 2023. \url{https://proceedings.neurips.cc/paper/2023/hash/1b44b878bb782e6954cd888628510e90-Abstract-Conference.html}

\bibitem{ref24} Andrew Zhao, Daniel Huang, Quentin Xu, Matthieu Lin, Yong-Jin Liu, and Gao Huang. ExpeL: LLM Agents Are Experiential Learners. In AAAI, vol. 38, no. 17, pp. 19632--19642, 2024. \url{https://doi.org/10.1609/aaai.v38i17.29936}

\bibitem{ref25} Matthias Felleisen, Robert Bruce Findler, Matthew Flatt, et al. The Racket Manifesto. In SNAPL, LIPIcs 32, pp. 113--128, 2015. \url{https://doi.org/10.4230/LIPIcs.SNAPL.2015.113}

\bibitem{ref26} Robert Bruce Findler and Matthias Felleisen. Contracts for Higher-Order Functions. In ICFP, pp. 48--59, 2002. \url{https://doi.org/10.1145/581478.581484}

\bibitem{ref27} Cameron Moy, Ryan Jung, and Matthias Felleisen. Contract Systems Need Domain-Specific Notations. In ECOOP, LIPIcs 333, pp. 42:1--42:24, 2025. \url{https://doi.org/10.4230/LIPIcs.ECOOP.2025.42}

\bibitem{ref28} Kevin Tew, James Swaine, Matthew Flatt, Robert Bruce Findler, and Peter Dinda. Places: Adding Message-Passing Parallelism to Racket. In DLS, pp. 69--80, 2011. \url{https://doi.org/10.1145/2047849.2047860}

\bibitem{ref29} Racket Contributors. The Racket Reference: Places. Official technical documentation, accessed 2026-10-16. \url{https://docs.racket-lang.org/reference/places.html}

\bibitem{ref30} Racket Contributors. The Racket Reference: Sandboxed Evaluation. Official technical documentation, accessed 2026-10-16. \url{https://docs.racket-lang.org/reference/Sandboxed_Evaluation.html}

\bibitem{ref31} Spring Team. Spring Boot Reference Documentation, 3.5 Series. Official technical documentation, accessed 2026-10-16. \url{https://docs.spring.io/spring-boot/3.5/reference/index.html}

\bibitem{ref32} PostgreSQL Global Development Group. PostgreSQL Documentation. Official technical documentation, accessed 2026-10-16. \url{https://www.postgresql.org/docs/current/}

\bibitem{ref33} Chris Richardson. Pattern: Transactional Outbox. Microservices.io, technical pattern documentation, accessed 2026-10-16. \url{https://microservices.io/patterns/data/transactional-outbox.html}

\bibitem{ref34} Sebastian Bruch, Siyu Gai, and Amir Ingber. An Analysis of Fusion Functions for Hybrid Retrieval. ACM Transactions on Information Systems, vol. 42, no. 1, Article 20, 2024. \url{https://doi.org/10.1145/3596512}

\bibitem{ref35} Dohyeon Lee, Seung-won Hwang, Kyungjae Lee, Seungtaek Choi, and Sunghyun Park. On Complementarity Objectives for Hybrid Retrieval. In ACL, vol. 1 (Long Papers), pp. 13357--13368, 2023. \url{https://doi.org/10.18653/v1/2023.acl-long.746}

\bibitem{ref36} pgvector Contributors. pgvector: Open-Source Vector Similarity Search for Postgres. Official software repository and documentation, accessed 2026-10-16. \url{https://github.com/pgvector/pgvector}

\bibitem{ref37} PostgreSQL Global Development Group. PostgreSQL Documentation: pg\_trgm --- Support for Similarity of Text Using Trigram Matching. Official technical documentation, accessed 2026-10-16. \url{https://www.postgresql.org/docs/current/pgtrgm.html}

\bibitem{ref38} Adyasha Maharana, Dong-Ho Lee, Sergey Tulyakov, Mohit Bansal, Francesco Barbieri, and Yuwei Fang. Evaluating Very Long-Term Conversational Memory of LLM Agents. In ACL, vol. 1 (Long Papers), pp. 13851--13870, 2024. \url{https://doi.org/10.18653/v1/2024.acl-long.747}

\bibitem{ref39} Di Wu, Hongwei Wang, Wenhao Yu, Yuwei Zhang, Kai-Wei Chang, and Dong Yu. LongMemEval: Benchmarking Chat Assistants on Long-Term Interactive Memory. In ICLR, 2025. \url{https://proceedings.iclr.cc/paper_files/paper/2025/hash/d813d324dbf0598bbdc9c8e79740ed01-Abstract-Conference.html}
\end{thebibliography}
\end{document}